\documentclass[letterpaper]{article}
\usepackage[preprint]{aaai2027}
\usepackage[hyphens]{url}
\usepackage{graphicx}
\usepackage{natbib}
\usepackage{caption}
\newcommand{\std}[1]{{\scriptsize$\pm$#1}}
\usepackage{booktabs}
\usepackage{amsfonts}
\usepackage{amssymb}
\usepackage{amsmath}
\usepackage{multirow}
\usepackage{bbding}

\title{RAIL-GAD: Relation-Aware Inconsistency Learning for Cross-Domain Zero-Shot Node Anomaly Detection on Multiplex Graphs}

\author{
    Chundong Liang\textsuperscript{\rm 1,2}\equalcontrib,
    Yongqi Huang\textsuperscript{\rm 1}\equalcontrib,
    Dongxiao He\textsuperscript{\rm 1}\corresponding,
    Peiyuan Li\textsuperscript{\rm 1},
    Ming Weng\textsuperscript{\rm 3},
    Zhiyong Feng\textsuperscript{\rm 1}
}
\affiliations{
    \textsuperscript{\rm 1}School of Computer Science and Technology, Tianjin University, Tianjin, China\\
    \textsuperscript{\rm 2}North China University of Science and Technology, Tangshan, Hebei, China\\
    \textsuperscript{\rm 3}School of Big Data and Artificial Intelligence, Guangxi University of Finance and Economics, Nanning, Guangxi, China\\
    \{liangchundong, yqhuang, hedongxiao, lipeiyuan04, zyfeng\}@tju.edu.cn, wengming@gxufe.edu.cn
}

\begin{document}

\makeatletter
\let\AAAIOriginalFootnoteSymbol\@fnsymbol
\renewcommand*{\@fnsymbol}[1]{%
  \ifcase\numexpr#1\relax
  \or \AAAIOriginalFootnoteSymbol{2}%
  \or \AAAIOriginalFootnoteSymbol{1}%
  \else \AAAIOriginalFootnoteSymbol{#1}%
  \fi
}
\maketitle
\let\@fnsymbol\AAAIOriginalFootnoteSymbol
\makeatother

\begin{abstract}
Multiplex graphs represent real-world systems in which nodes interact through multiple types of relations. Multiplex graph anomaly detection (MGAD) aims to identify nodes that exhibit anomalous behavior within individual relations or inconsistent behavior across relations, with important applications in financial fraud detection, cybersecurity, and other risk-sensitive domains. However, existing MGAD methods typically require retraining on each target graph, limiting their generalization to unseen domains. We argue that a generalizable MGAD model should learn a transferable criterion of relational consistency, both within individual relations and across relations. Based on this insight, we propose RAIL-GAD, a Relation-Aware Inconsistency Learning framework for cross-domain zero-shot node Anomaly Detection on multiplex Graphs. RAIL-GAD employs a complementary dual-expert architecture. The relation expert captures inconsistencies across relations for each node, while the neighborhood expert captures discrepancies between nodes and their neighborhoods within each relation. Moreover, a collaborative objective encourages the experts to specialize in different anomaly patterns, and their scores are combined for direct inference on unseen graphs without target-domain adaptation. Experiments on four multiplex graphs demonstrate that RAIL-GAD consistently outperforms existing baselines in zero-shot cross-domain settings. Further analyses validate the effectiveness of its inconsistency modeling and adaptive dual-expert integration.
\end{abstract}

\begin{links}
    \link{Code}{https://github.com/hedongxiao-tju/RAIL-GAD}
\end{links}

\section{Introduction}

Graph anomaly detection (GAD) identifies anomalous nodes in applications such as fraud detection and cybersecurity~\cite{survey1,survey2,survey3,chai2022can,hajamydeen2016unsupervised}. In real-world systems, nodes are often connected through multiple relations, each reflecting a different aspect of their behavior~\cite{hgnn,ghnnsurvey1,ghnnsurvey2, ijcai2026p309}. For example, a fraudulent account may maintain normal transactions while sharing devices or social ties with anomalous accounts. Such anomalies may arise within a specific relation or from behavioral conflicts across relations, making multiplex GAD particularly challenging~\cite{SFGA,jiang2025survey}.

Beyond relational complexity, anomalies in multiplex graphs are typically rare and expensive to annotate, making anomaly labels scarce for newly encountered graphs~\cite{COMMANDER}. Although unsupervised GAD methods alleviate the reliance on anomaly labels, they still require customized training for each target graph. However, multiplex graphs from different domains often differ substantially in their relational schemas, topologies, and anomaly patterns, preventing existing detectors from directly performing zero-shot inference on unseen graphs. 
This motivates pre-training a generalist anomaly detector on multiple source graph domains and transferring it to unseen target graphs, without requiring target-domain labels, retraining, or fine-tuning.

Recent generalist GAD methods pre-train models across multiple domains for seamless zero-shot transfer to unseen target graphs~\cite{ARCZero, UNPrompt, AnomalyGFM}. However, these methods commonly assume single-relation topologies, making them incapable of modeling multi-relational anomaly patterns. Although multiplex graphs can be processed by collapsing multiple relations into a single-relation graph, such oversimplification discards relation identities and cross-relation interactions, thereby hiding critical anomaly evidence like relational conflicts~\cite{PCGNN,CAREGNN}.


Table~\ref{tab:baseline} summarizes the problem settings addressed by recent state-of-the-art GAD methods. As shown, none of the existing methods are designed for cross-domain zero-shot node anomaly detection on multiplex graphs. Solving such a problem is non-trivial: a naive combination of a multiplex graph encoder and a cross-domain pre-training framework is far from sufficient. On one hand, hard-coded, source-specific anomaly patterns fail to generalize to unseen target graphs. On the other hand, existing cross-domain graph pre-training frameworks fall short of supporting the diverse anomaly patterns inherent in multiplex graphs~\cite{chen2024consistency,yu2025dynamic}. These difficulties lead to two main challenges:

(C1) \emph{How to capture diverse anomaly patterns under domain shifts}. Anomalies in multiplex graphs may arise from conflicts across different relations or from discrepancies between a node and its relation-specific neighborhoods. These anomaly patterns may occur separately or together, requiring complementary detection mechanisms that can be effectively combined during zero-shot inference. 

(C2) \emph{How to learn a relation-aware yet transferable anomaly detector}. Graph domains often differ in features, relations, and structures. A detector that relies on a fixed relational schema or feature space may overfit to the source domains. The model needs to use multi-relational information without depending on domain-specific knowledge.

\begin{figure}[t]
\centering
\includegraphics[width=\linewidth]{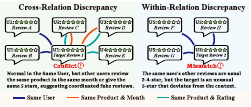} 
\caption{Two anomaly patterns in a YelpChi multiplex review graph. Cross-relation discrepancy arises from conflicting evidence across relation-specific neighborhoods, whereas within-relation discrepancy arises when a target review deviates from its neighborhood under a specific relation.}
\label{motivation}
\end{figure}

To address these challenges, we revisit which anomaly criterion transfer across graphs. We claim that normal nodes satisfy a broader consistency principle: their representations across different relations stay mutually explainable and closely match their local contextual neighborhoods. Anomalous nodes, however, violate this principle. Their anomalous behaviors, which may manifest under certain relations, induce cross-relational inconsistency among the affected relational views and the remaining relational views, as well as contextual discrepancies within these affected relation views. Despite domain-specific distribution shifts, these within-graph consistency principle and its violations remain fundamental and persistent across different graphs.

Based on this observation, we argue that a transferable detector should not memorize domain-specific representations or absolute anomaly prototypes. Instead, it should learn a domain-invariant criterion that quantifies consistency violations through within-graph relative discrepancies, which remain stable despite distribution shifts. Guided by this insight, we propose RAIL-GAD, a multi-domain pre-trained framework for zero-shot anomaly detection on multiplex graphs. RAIL-GAD explicitly models anomalies via two complementary perspectives: a relation modeling expert that quantifies cross-relation behavioral conflicts, and a neighborhood modeling expert that evaluates discrepancies between a node and its context within each relation. By transforming absolute representations into normalized discrepancy signals, RAIL-GAD transfers a universal criterion for measuring consistency violations. RAIL-GAD adopts a collaborative dual-expert objective that selectively routes anomaly-specific learning signals to the two experts, encouraging them to develop complementary detection capabilities. During zero-shot inference, RAIL-GAD directly integrates anomaly scores of two experts to rank nodes in unseen target graphs, without any target-domain training or fine-tuning.

In summary, we make the following contributions:

\begin{itemize}
    \item We study zero-shot cross-domain node anomaly detection on multiplex graphs. We learn to identify multi-relational inconsistencies that generalize across domains, enabling anomaly detection on unseen graphs without target-domain training or fine-tuning.
    
    \item We characterize anomalies from two complementary perspectives, i.e., cross-relation inconsistency and node-neighborhood inconsistency, and establish a unified cross-domain criterion through scale-stable relative discrepancies. Building upon this, we develop two experts and enable their complementary collaboration, formulating the proposed RAIL-GAD model.
    
    \item Experiments across multiple multiplex graph domains show that RAIL-GAD consistently outperforms existing zero-shot GAD methods. Further analyses verify the contribution of its main components.
\end{itemize}


\begin{table}[t]
\centering
\small
\setlength{\tabcolsep}{2pt}
\begin{tabular}{lcccc}
\toprule
\textbf{Method} & \textbf{Multi-rel.} & \textbf{Cross-domain} & \textbf{Zero-shot} & \textbf{\#Params.} \\
\midrule
ARC$_{\rm zero}$ & \XSolidBrush & \CheckmarkBold & \CheckmarkBold & 152K \\
OWLEYE            & \XSolidBrush & \CheckmarkBold & \CheckmarkBold & 813K \\
UNPrompt          & \XSolidBrush & \CheckmarkBold & \CheckmarkBold & 42K \\
AnomalyGFM        & \XSolidBrush & \CheckmarkBold & \CheckmarkBold & 54K \\
\midrule
ADA-GAD           & \XSolidBrush  & \XSolidBrush & \CheckmarkBold & 57K \\
ChiGAD            & \CheckmarkBold & \XSolidBrush & \XSolidBrush  & 86K \\
UMGAD             & \CheckmarkBold & \XSolidBrush & \CheckmarkBold & 29K \\
SFGA              & \CheckmarkBold & \XSolidBrush & \CheckmarkBold & 34K \\
\midrule
\textbf{RAIL-GAD} & \CheckmarkBold & \CheckmarkBold & \CheckmarkBold & 51K \\
\bottomrule
\end{tabular}
\caption{Comparison between existing GADs and our work.}
\label{tab:baseline}
\end{table}

\section{Related Work}

\paragraph{Cross-Domain Node Anomaly Detection.}
Early cross-domain graph anomaly detection (GAD) primarily adopts a \emph{domain-adaptation} paradigm~\cite{kim2022graph,roy2024gad,tang2022rethinking}. For example, COMMANDER aligns source and target feature spaces, coupling a transferred anomaly classifier with attribute reconstruction~\cite{COMMANDER}. ACT learns target normality via contrastive learning and performs anomaly-aware one-class alignment against labeled source nodes~\cite{ACT}. However, both methods require optimization on specified graphs and implicitly assume overlapping source-target feature spaces, preventing zero-shot deployment on entirely unseen domains. To eliminate target-side training, recent \emph{generalist} GAD methods have emerged. ARC and its zero-shot variant, ARC$_{\rm zero}$, score nodes by constructing pseudo-normal contexts and measuring ego-neighbor residuals~\cite{ARCZero,liu2024arc}. UNPrompt estimates attribute predictability using unified neighborhood prompts~\cite{UNPrompt}, AnomalyGFM aligns node residuals with graph-agnostic prototypes~\cite{AnomalyGFM}, and OWLEYE reconstructs nodes from an expandable cross-domain dictionary of normal patterns~\cite{OWLEYE}. Despite their transferability, these methods are designed for  single-relation homogeneous graphs. Forcing these methods onto multiplex graphs inevitably disregards  relation-specific semantics and inter-relation abnormal signal, thereby degrading detection performance.

\paragraph{Node Anomaly Detection on Multiplex Graphs.}
Multi-relational GAD typically falls into two paradigms: supervised relation-aware aggregation and unsupervised multi-view reconstruction. Supervised methods leverage label feedback to filter noisy relations: CARE-GNN utilizes reinforcement learning for relation-wise neighbor selection~\cite{CAREGNN}, PC-GNN employs class-balanced sampling~\cite{PCGNN}, GAGA injects relational encodings into a Transformer~\cite{GAGA}, and DiG-In-GNN mitigates feature/structural camouflage via contrastive guidance~\cite{DiGInGNN}. From a spectral standpoint, ChiGAD models heterogeneous structures using meta-path Chi-square wavelet filters~\cite{ChiGAD}. While effective, these methods depend heavily on rich task labels and are tightly bound to a fixed graph schema. Unsupervised alternatives focus on multi-view representation learning. AnomMAN attentively fuses single-view encodings for joint attribute-structure reconstruction~\cite{AnomMAN}, ADA-GAD reduces anomaly contamination prior to reconstruction~\cite{ADAGAD}, UMGAD combines masked reconstruction with contrastive learning~\cite{UMGAD}, and SFGA incorporates relation-separated autoencoders with similarity constraints~\cite{SFGA}. Although these models preserve relational heterogeneity, they are bound to fixed relation schemas and trained on a single domain, failing to generalize to unseen graphs for zero-shot detection. To bridge this gap, our method extracts relation-agnostic intra- and cross-relation inconsistency evidence from source domains, enabling zero-shot detection on unseen multiplex graphs.

\section{Preliminaries}

In this paper, we investigate the problem of cross-domain zero-shot graph anomaly detection on multiplex graphs. A multiplex graph contains a common set of nodes connected through multiple types of relations~\cite{melton2023muxgnn,fu2023multiplex,yu2022multiplex}. Formally, the $d$-th graph domain is denoted as
\begin{equation}
\mathcal{G}^{(d)}
=
\{
\mathcal{V}^{(d)},
\mathbf{X}^{(d)},
\{\mathcal{E}^{(d)}_r\}_{r=1}^{R_d},
\mathbf{y}^{(d)}
\},
\end{equation}
where $\mathcal{V}^{(d)}$ is a set of $N_d$ nodes, $\mathbf{X}^{(d)}\in\mathbb{R}^{N_d\times F_d}$ denotes node features, and $\mathcal{E}^{(d)}_r$ is the edge set associated with the $r$-th relation. $R_d$ denotes the number of relations, which may vary across graph domains. For each relation $r$, we use $\mathbf{A}^{(d)}_r\in\mathbb{R}^{N_d\times N_d}$ to denote its adjacency matrix. The relation-specific neighborhood of node $v_i$ is defined as $\mathcal{N}^{(d)}_r(i) = \{v_j\in\mathcal{V}^{(d)}\mid(v_j,v_i)\in\mathcal{E}^{(d)}_r\}$. The node label $y_i^{(d)}\in\{0,1\}$ indicates whether $v_i$ is normal or anomalous, where $0$ indicates normal while $1$ indicates abnormal.

In the cross-domain zero-shot setting, we consider a collection of labeled pre-training source graphs $\mathcal{D}_{s}=\{\mathcal{G}^{(1)},\mathcal{G}^{(2)},\ldots,\mathcal{G}^{(D)}\}$ and an unseen target graph $\mathcal{G}^{(t)}$. The source and target graphs may differ in feature distributions, relation semantics and counts, and topological characteristics. Our goal is to learn a transferable anomaly detector:
\begin{equation}
\mathcal{S}
=
f_{\theta}
\left(
\mathcal{V},
\mathbf{X},
\left\{\mathcal{E}_r\right\}_{r=1}^{R}
\right),
\end{equation}
where $s_i\in\mathcal{S}$ is a scalar, indicating the score of node $v_i$ being anomalous. The detector $f_{\theta}$ is trained on $\mathcal{D}_{s}$ with all source-domain labels, and can be directly applied to the unseen target graph $\mathcal{G}^{(t)}$ without any retraining, fine-tuning, or access to target-domain labels.

\section{Methodology}

In this section, we present RAIL-GAD, a relation-aware inconsistency learning framework for cross-domain zero-shot node anomaly detection on multiplex graphs. 
RAIL-GAD consists of three components: (i) unified context construction, which aligns feature dimensions and performs one-step topology propagation to construct neighborhood contexts; (ii) dual-expert inconsistency modeling, where the relation expert captures cross-relation conflicts and the neighborhood expert measures relation-specific node-neighborhood discrepancies; and (iii) collaborative expert optimization, which routes stronger learning signals from different anomaly patterns to their better-matched experts, encouraging the two experts to develop distinct yet complementary detection capabilities. During downstream inference, RAIL-GAD integrates scores of the two experts and derives the final prediction, without target-domain retraining or fine-tuning. We discuss each component in the following subsections.

\subsection{Unified Context Construction}

Graphs from different domains generally have diverse feature dimensions and relation schemas. RAIL-GAD first establishes a unified input dimension and then extracts local contexts separately from different relations.

\paragraph{Feature Dimension Alignment.} Unlike most cross-domain GAD methods that rely on semantically aligned feature spaces, RAIL-GAD detects anomalies through within-graph inconsistency modeling and therefore does not require explicit semantic alignment across domains. Therefore, for the node feature matrix $\mathbf{X}^{(d)}$ of each graph $\mathcal{G}^{(d)}$, we independently apply a lightweight PCA projection~\cite{PCA} to project it into a common dimension $F$:
\begin{equation}
\label{eq:pca}
\widetilde{\mathbf{X}}^{(d)}
=
\operatorname{PCA}
(
\mathbf{X}^{(d)}
)
\in
\mathbb{R}^{N_d\times F}.
\end{equation}

\paragraph{One-Step Propagation.} We aggregate neighboring node features to construct relation-specific neighborhood contexts. Given a multiplex graph $\mathcal{G}$ with $R$ relations, we first augment its adjacency matrices as follows:
\begin{equation}
\mathcal{A}
=
\left\{
\mathbf{A}_1,\mathbf{A}_2,\ldots,\mathbf{A}_R,\mathbf{A}_f
\right\},
\end{equation}
where $\mathbf{A}_r$ denotes the topology under relation $r$, and $\mathbf{A}_f$ denotes the fused topology obtained by taking the union of all relation-specific topology, i.e., $\mathbf{A}_f=\mathbb{I}(\sum_{r=1}^{R}\mathbf{A}_r>0)$, where $\mathbb{I}(\cdot)$ is the element-wise indicator function.

RAIL-GAD then performs one-step propagation over each relation-specific topology and the fused topology:
\begin{equation}
\mathbf{H}_r
=
\widetilde{\mathbf{A}}_r
\widetilde{\mathbf{X}},
\qquad
\mathbf{H}_f
=
\widetilde{\mathbf{A}}_f
\widetilde{\mathbf{X}},
\end{equation}
where $\widetilde{\mathbf{X}}$ is aligned feature and $\widetilde{\mathbf{A}}$ is normalized adjacency matrix $\widetilde{\mathbf{A}}=\mathbf{D}^{-\frac{1}{2}}\left(\mathbf{A}+\alpha\mathbf{I}\right)\mathbf{D}^{-\frac{1}{2}}$, with $\mathbf{D}$ the degree matrix of $\mathbf{A}+\alpha\mathbf{I}$, and $\alpha$ the self-loop weight. $\mathbf{H}_r$ represents the neighborhood context induced by relation $r$, while $\mathbf{H}_f$ indicates the fused neighborhood context.

Both feature dimension alignment and one-step propagation require no training and can therefore be precomputed. The aligned node features $\widetilde{\mathbf{X}}$, relation-specific contexts $\{\mathbf{H}_r\}_{r=1}^{R}$, and fused context $\mathbf{H}_f$ serve as inputs to the subsequent experts for constructing relative inconsistency signals.

\begin{figure}[t]
  \centering
  \includegraphics[width=\linewidth]{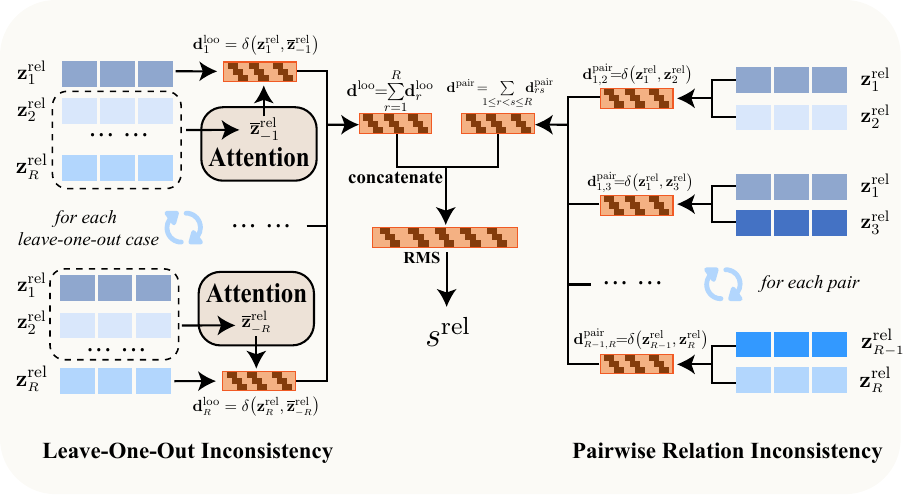}
  \caption{The architecture of relation modeling expert.}
  \label{fig:relation_expert}
\end{figure}

\subsection{Relation Modeling Expert}
The relation modeling expert (Figure~\ref{fig:relation_expert}) detects anomalous nodes by measuring cross-relation representational discrepancies from two perspectives: leave-one-out inconsistency and pairwise inconsistency.

Before measuring inconsistency, we map each relation-specific context into a common latent space as $\mathbf{Z}^{\mathrm{rel}}_r=P_{\mathrm{rel}}(\mathbf{H}_r)$, where $P_{\mathrm{rel}}(\cdot)$ is an MLP shared across all relations and graph domains. Thus, the shared projection enables the expert to generalize across graphs with different sets of relations.

\paragraph{Leave-One-Out Inconsistency.} For each relation $r$, we hold out its representation and employ semantic attention~\cite{HAN, GAT} to aggregate the remaining relational views for each node:
\begin{equation}
\label{eq:attention1}
\alpha_{s}^{(-r)}
=
\operatorname{softmax}_{s\ne r}
\left(
\mathbf{q}_{\mathrm{rel}}^{\top}
\tanh\!\left(
\mathbf{W}_{\mathrm{rel}}
\mathbf{z}^{\mathrm{rel}}_{s}
+
\mathbf{b}_{\mathrm{rel}}
\right)
\right),
\end{equation}
\begin{equation}
\label{eq:attention2}
\qquad
\overline{\mathbf{z}}^{\mathrm{rel}}_{-r}
=
\sum\nolimits_{s\ne r}
\alpha_{s}^{(-r)}
\mathbf{z}^{\mathrm{rel}}_{s},
\end{equation}
where $\mathbf{W}_{\mathrm{rel}}$, $\mathbf{b}_{\mathrm{rel}}$, and $\mathbf{q}_{\mathrm{rel}}$ are learnable parameters, $\overline{\mathbf{z}}^{\mathrm{rel}}_{-r}$ is leave-one-out aggregated representation for a node. We then compare the aggregated representation with the held-out relational representation:
\begin{equation}
\mathbf{d}^{\mathrm{loo}}_{r}
=
\delta\!\left(
\mathbf{z}^{\mathrm{rel}}_{r},
\overline{\mathbf{z}}^{\mathrm{rel}}_{-r}
\right)
=
\frac{|\mathbf{z}^{\mathrm{rel}}_{r}-\overline{\mathbf{z}}^{\mathrm{rel}}_{-r}|}
{|\mathbf{z}^{\mathrm{rel}}_{r}|+|\overline{\mathbf{z}}^{\mathrm{rel}}_{-r}|},
\end{equation}
where $\delta(\cdot,\cdot)$ denotes the element-wise relative discrepancy operator that transforms domain-dependent representations into more scale-stable within-graph inconsistency signals. We then combine the leave-one-out discrepancies via sum pooling:
\begin{equation}
  \mathbf{d}^{\mathrm{loo}}
=
\sum\nolimits_{r=1}^{R}
\mathbf{d}^{\mathrm{loo}}_{r}.  
\end{equation}

\paragraph{Pairwise Relation Inconsistency.} In addition to the leave-one-out inconsistency, we explicitly capture finer-grained discrepancies between every pair of relations for a node:
\begin{equation}
\mathbf{d}^{\mathrm{pair}}_{rs}
=
\delta\!\left(
\mathbf{z}^{\mathrm{rel}}_{r},
\mathbf{z}^{\mathrm{rel}}_{s}
\right),
\qquad
1\le r<s\le R,
\end{equation}
all pairwise discrepancies are subsequently aggregated via sum pooling:
\begin{equation}
\mathbf{d}^{\mathrm{pair}}
=
\sum\nolimits_{1\le r<s\le R}
\mathbf{d}^{\mathrm{pair}}_{rs}.
\end{equation}

Finally, we concatenate the leave-one-out and pairwise discrepancy vectors and calculate the final relation-expert anomaly score:
\begin{equation}
\mathbf{g}^{\mathrm{rel}}
=
\mathbf{d}^{\mathrm{loo}}
\mathbin\Vert
\mathbf{d}^{\mathrm{pair}},
\qquad
s^{\mathrm{rel}}
=
\operatorname{RMS}(\mathbf{g}^{\mathrm{rel}}),
\end{equation}
where $\operatorname{RMS}(\cdot)$ is the root mean square operator calculated as $\operatorname{RMS}(\mathbf{z}) = \sqrt{\Vert{}\mathbf{z}\Vert{}_2^2 / \operatorname{dim}(\mathbf{z}) + \epsilon}$. The RMS operation summarizes the multi-dimensional inconsistencies in $\mathbf{g}^{\mathrm{rel}}$ into a dimension-invariant score, where a larger value signifies a higher likelihood of being an anomalous node.

\begin{figure}[t]
  \centering
  \includegraphics[width=\linewidth]{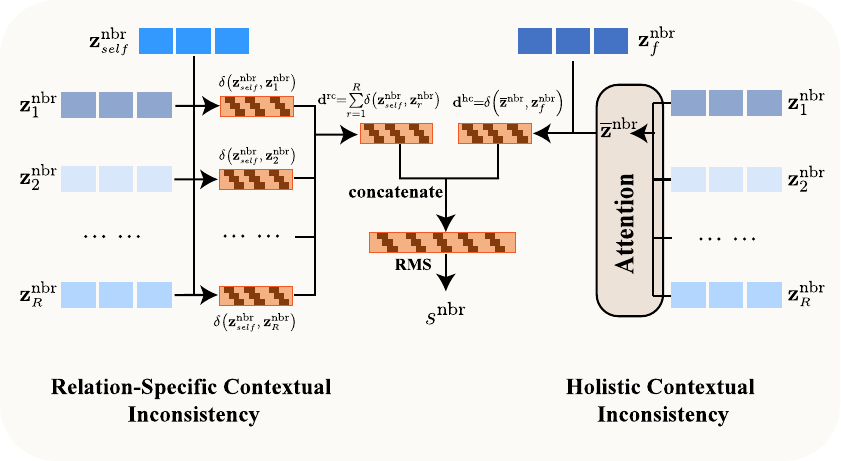}
  \caption{The architecture of neighborhood modeling expert.}
  \label{fig:neighbor_expert}
\end{figure}

\subsection{Neighborhood Modeling Expert}

The neighborhood modeling expert (Figure~\ref{fig:neighbor_expert}) captures a complementary anomaly pattern by measuring discrepancies between a node and its local neighborhood contexts. Similar to relation expert, it employs another MLP $P_{\mathrm{nbr}}(\cdot)$ to encode the node itself, relation-specific neighborhood contexts, and fused neighborhood context as $\mathbf{Z}^{\mathrm{nbr}}_{self}$, $\mathbf{Z}^{\mathrm{nbr}}_r$ and $\mathbf{Z}^{\mathrm{nbr}}_f$, respectively. Based on these representations, the expert measures both relation-specific and holistic contextual inconsistencies.


\paragraph{Relation-Specific Contextual Inconsistency.} Within each relation, we measure the discrepancy between the node representation and its corresponding contextual representation and then aggregate the resulting discrepancy vectors via sum pooling:
\begin{equation}
\mathbf{d}^{\mathrm{rc}}
=
\sum\nolimits_{r=1}^{R}
\delta\!\left(
\mathbf{z}^{\mathrm{nbr}}_{self},
\mathbf{z}^{\mathrm{nbr}}_{r}
\right).
\end{equation}

\paragraph{Holistic Contextual Inconsistency.} We apply the same semantic attention mechanism introduced in relation expert, i.e., Eq.~\eqref{eq:attention1} and \eqref{eq:attention2}, to aggregate all relation-specific contextual representations for a node:
\begin{equation}
 \overline{\mathbf{z}}^{\mathrm{nbr}}
=
\operatorname{Attn}_{\mathrm{nbr}}
\left(
\left\{
\mathbf{z}^{\mathrm{nbr}}_{r}
\right\}_{r=1}^{R}
\right).   
\end{equation}

The aggregated representation is subsequently compared with the contextual representation derived from the fused topology:
\begin{equation}
   \mathbf{d}^{\mathrm{hc}}
=
\delta\!\left(
\overline{\mathbf{z}}^{\mathrm{nbr}},
\mathbf{z}^{\mathrm{nbr}}_{f}
\right). 
\end{equation}

This comparison measures whether the relation-specific neighborhood evidence is consistent with the holistic neighborhood structure. Finally, we concatenate the relation-specific and holistic discrepancy vectors and calculate their root mean square as the neighborhood-expert anomaly score:
\begin{equation}
 \mathbf{g}^{\mathrm{nbr}}
=
\mathbf{d}^{\mathrm{rc}}
\mathbin\Vert
\mathbf{d}^{\mathrm{hc}},
\qquad
s^{\mathrm{nbr}}
=
\operatorname{RMS}(\mathbf{g}^{\mathrm{nbr}}).
\end{equation}

Thus, the two experts follow a unified relative-inconsistency principle while detecting cross-relation inconsistency and node-neighborhood contextual inconsistency from complementary perspectives.

\subsection{Collaborative Dual-Expert Optimization}

In RAIL-GAD, the two experts capture different anomaly patterns. Intuitively, a normal node should exhibit low inconsistency under both experts, whereas an anomalous node may violate either cross-relation consistency or node-neighborhood consistency. Accordingly, we equally minimize the two expert scores for normal nodes, but for anomalous nodes, we aggregate their expert scores via a log-sum-exp operation:
\begin{equation}
\label{eq:log_sum_exp}
s^{\mathrm{or}}
=
\frac{1}{\beta}
\log\!\left(
\exp\!\left(\beta s^{\mathrm{rel}}\right)
+
\exp\!\left(\beta s^{\mathrm{nbr}}\right)
\right), 
\end{equation}
where $\beta>0$ is a temperature parameter. The log-sum-exp operation serves as a smooth approximation of $\max(s_i^{\mathrm{rel}},s_i^{\mathrm{nbr}})$, which approaches the maximum as $\beta$ increases~\cite{nesterov2005smooth}. Consequently, the expert producing the larger anomaly score will dominate $s^{\mathrm{or}}$, and will receive a stronger optimization signal. This design allows either expert to explain an anomalous node, thereby preserving their complementary detection capabilities.

Therefore, the complete objective for source graph $\mathcal{G}^{(d)}$ is
\begin{equation}
\label{eq:loss}
\begin{split}
\mathcal{L}^{(d)} 
&= \frac{1}{2|\mathcal{V}^{(d)}_{0}|} \sum_{v_i\in\mathcal{V}^{(d)}_{0}} (s_i^{\mathrm{rel}}+s_i^{\mathrm{nbr}}) \\
&\quad + \frac{1}{|\mathcal{V}^{(d)}_{1}|} \sum_{v_i\in\mathcal{V}^{(d)}_{1}} [m-s_i^{\mathrm{or}}]_+,
\end{split}
\end{equation}
where $0$ and $1$ indicate normal and abnormal, respectively. $[x]_+=\max(0,x)$, requiring at least one expert score of each anomalous node to exceed the margin $m$.

For multi-domain pre-training, we optimize the model using the average loss over all source graphs. During downstream zero-shot inference, we directly average $s^{\mathrm{rel}}$ and $s^{\mathrm{nbr}}$ as the final anomaly score.

\section{Experiments}

\subsection{Experimental Setup}

\paragraph{Datasets.} We evaluate RAIL-GAD on four public multiplex graphs: two graphs with real-world fraud anomalies, i.e., Amazon and YelpChi~\cite{CAREGNN}, and two graphs with manually injected synthetic anomalies, i.e., IMDB and Freebase~\cite{HAN,mo2023multiplex}. Following prior research~\cite{SFGA, ding2019deep}, we construct both structural and feature anomalies in IMDB and Freebase. Since the raw features of Freebase are unavailable, we first generate node embeddings via metapath2vec~\cite{dong2017metapath2vec,he2022analyzing} as alternative features, and then perform anomaly injection. The statistics are summarized in Table~\ref{tab:dataset}.

\begin{table}[t]
\centering
\small
\setlength{\tabcolsep}{2pt}
\begin{tabular}{lrcrcc}
\toprule
\textbf{Dataset} & \textbf{\#Nodes} & \textbf{Relations} & \textbf{\#Edges} & \textbf{Feat. Dim.} & \textbf{Anomalies} \\
\midrule
\multirow{2}{*}{IMDB}   & \multirow{2}{*}{4,780}    & MAM  & 98,110   & \multirow{2}{*}{1,232} & 400 \\
                        &                           & MDM  & 21,018   &                        & (8.37\%) \\
\midrule
\multirow{3}{*}{Freebase}   & \multirow{3}{*}{3,492}    & MAM & 254,702 & \multirow{3}{*}{32}   & \multirow{3}{*}{\shortstack[c]{400\\(11.45\%)}} \\
                            &                           & MDM & 8,404   &                       &  \\
                            &                           & MWM & 10,706  &                       &  \\
\midrule
\multirow{3}{*}{Amazon} & \multirow{3}{*}{11,944}   & UPU & 175,608     & \multirow{3}{*}{25}   & \multirow{3}{*}{\shortstack[c]{821\\(6.87\%)}} \\
                        &                           & USU & 3,566,479   &                       & \\
                        &                           & UVU & 1,036,737   &                       & \\
\midrule
\multirow{3}{*}{YelpChi}    & \multirow{3}{*}{45,954}   & RUR & 49,315      & \multirow{3}{*}{32}   & \multirow{3}{*}{\shortstack[c]{6,674\\(14.52\%)}} \\
                            &                           & RTR & 573,616     &                       & \\
                            &                           & RSR & 3,402,742   &                       & \\
\bottomrule
\end{tabular}
\caption{Dataset statistics.}
\label{tab:dataset}
\end{table}

\begin{table*}[t!]
\centering
\small
\setlength{\tabcolsep}{3pt}
\begin{tabular}{lcccccccccc}
\toprule
\multirow{2}{*}{Method}
& \multicolumn{2}{c}{Amazon} & \multicolumn{2}{c}{YelpChi}
& \multicolumn{2}{c}{IMDB} & \multicolumn{2}{c}{Freebase} 
& \multicolumn{2}{c}{Average} \\
\cmidrule(lr){2-3}\cmidrule(lr){4-5}\cmidrule(lr){6-7}\cmidrule(lr){8-9}\cmidrule(lr){10-11}
& AUROC & AUPRC & AUROC & AUPRC & AUROC & AUPRC & AUROC & AUPRC & AUROC & AUPRC \\
\midrule
ARC$_{\rm zero}$ & 74.97\std{2.93} & 31.73\std{5.42} & 54.97\std{0.98} & 16.83\std{0.70} & 70.99\std{0.41} & 33.98\std{1.05} & 58.10\std{0.49} & 08.23\std{0.76} & 64.76 & 22.69 \\
OWLEYE           & 67.04\std{5.98} & 24.09\std{2.83} & 57.94\std{0.51} & 18.89\std{0.35} & 71.11\std{0.08} & 30.73\std{0.34} & \underline{74.66\std{0.97}} & \underline{18.55\std{0.95}} & 67.69 & 23.07\\
UNPrompt         & 61.24\std{8.89} & 15.44\std{5.00} & 52.28\std{2.95} & 14.94\std{1.41} & 49.84\std{0.95} & 09.12\std{0.72} & 66.40\std{0.56} & 15.88\std{4.35} & 57.44 & 13.85 \\
AnomalyGFM       & 63.52\std{8.26} & 11.55\std{6.53} & 56.25\std{1.05} & 17.56\std{0.89} & 61.16\std{0.76} & 11.39\std{0.21} & 50.76\std{1.30} & 05.93\std{0.20} & 57.92 & 11.61 \\
\midrule
ADA-GAD          & \textbf{87.06\std{0.14}} & \textbf{37.36\std{0.43}} & 60.08\std{0.13} & \underline{23.69\std{0.09}} & 71.25\std{0.16} & 25.44\std{5.19} & 71.44\std{2.46} & 13.41\std{1.25} & \underline{72.46} & \underline{24.98} \\
ChiGAD           & 81.00\std{1.72} & 30.57\std{2.14} & 57.33\std{5.46} & 17.63\std{2.28} & 58.32\std{0.66} & 13.73\std{1.95} & 46.33\std{2.47} & 06.74\std{0.90} & 60.75 & 17.17 \\
UMGAD            & 74.98\std{5.75} & 20.92\std{3.69} & \underline{61.05\std{0.45}} & 23.19\std{0.55} & 71.44\std{0.51} & 34.82\std{2.95} & 70.10\std{5.15} & 16.21\std{2.26} & 69.39 & 23.79 \\
SFGA             & 67.04\std{5.98} & 24.09\std{2.83} & 58.44\std{1.43} & 19.15\std{1.40} & \underline{73.10\std{0.98}} & \underline{37.25\std{0.83}} & 69.77\std{4.23} & 17.95\std{6.38} & 67.09 & 24.61 \\
\midrule
\textbf{RAIL-GAD}& \underline{84.55\std{0.04}} & \underline{33.33\std{1.04}} & \textbf{74.82\std{0.03}} & \textbf{30.72\std{0.04}} & \textbf{74.03\std{0.00}} & \textbf{39.59\std{0.00}} & \textbf{82.22\std{0.01}} & \textbf{48.35\std{0.09}} & \textbf{78.92} & \textbf{37.99} \\
\bottomrule
\end{tabular}
\caption{Zero-shot node anomaly detection results. Best and second-best results are bolded and underlined. "Average" indicates the average results over 4 datasets.}
\label{tab:main}
\end{table*}

\paragraph{Baselines.}
To our knowledge, no generalist GAD models are designed for multiplex graphs. We therefore compare RAIL-GAD with eight state-of-the-art GAD baselines grouped into two categories:

\begin{itemize}
\item \emph{Generalist GAD methods}, including ARC$_{\rm zero}$~\cite{ARCZero}, OWLEYE~\cite{OWLEYE}, UNPrompt~\cite{UNPrompt}, and AnomalyGFM~\cite{AnomalyGFM}. Although these methods achieve SOTA results on single-relation graphs, they fail to capture the rich semantic information inherent in multiplex structures.
\item \emph{Domain-specific GAD methods}, including ADA-GAD~\cite{ADAGAD}, ChiGAD~\cite{ChiGAD}, UMGAD~\cite{UMGAD}, and SFGA~\cite{SFGA}. ADA-GAD targets single-relation graphs, while the other three support multiplex graphs. All four are trained and evaluated within a single domain. 
\end{itemize}

We make three minimal changes to the baselines to support multi-domain pre-training and zero-shot detection on multiplex graphs. First, we align node feature dimensions as in Eq.~\eqref{eq:pca}. And then, for single-relation methods, we collapse the multiplex graph into a single homogeneous graph as their input, which is similar to our fused adjacency matrix $\mathbf{A}_f$. For domain-specific baselines, we share their encoders across relations to adapt to varying numbers of relations across different graphs. Consequently, these modified baselines can be pre-trained on multiple source graphs and directly applied to unseen target graphs for zero-shot prediction, with their original anomaly scoring functions preserved.

\paragraph{Experimental Details.}
We conduct a leave-one-domain-out cross-validation: in each fold, one graph is held out for zero-shot evaluation while the remaining three graphs serve as pre-training graphs. For RAIL-GAD, we unified feature dimension $F=32$. We used a three-layer MLP with hidden dimension of $128$ and dropout rate of $0.2$. We set $\beta = 20$ in Eq.~\eqref{eq:log_sum_exp} and $m = 0.5$ in Eq.~\eqref{eq:loss}. We optimized the model using AdamW with a learning rate of $5 \times 10^{-5}$. For baselines, we just unified all feature dimensions to $32$ while keeping their default hyperparameter settings unchanged. We adopt AUROC and AUPRC as evaluation metrics. AUROC measures the overall ranking quality across different decision thresholds, whereas AUPRC focuses more strongly on anomalous nodes and is particularly informative under the severe class imbalance inherent in GAD. Higher values indicate better performance for both metrics. All models are trained for up to $200$ epochs with an early stopping patience of $20$, and we report the average results of $10$ runs.

\subsection{Experimental Results}

\paragraph{Comparison with Baselines.}
Table \ref{tab:main} reports the zero-shot node anomaly detection results. Overall, RAIL-GAD achieves the highest average AUROC and AUPRC, exceeding the strongest baseline by 6.46 and 13.01 percentage points, respectively. Specifically, RAIL-GAD ranks first on six of the eight dataset-metric pairs and second on the remaining two. The improvement is particularly substantial on YelpChi and Freebase. Although ADA-GAD performs better on Amazon, its performance varies considerably across the other targets. In contrast, RAIL-GAD maintains consistently strong results, indicating that relative inconsistency provides a more transferable detection criterion under heterogeneous domain shifts. Generalist GAD methods (e.g., ARC$_{\rm zero}$, OWLEYE) generally exhibit poor performance, primarily because they lack tailored designs for multiplex graphs. In contrast, although multiplex GAD methods (e.g., ADA-GAD, UMGAD, SFGA) are not specifically designed for cross-domain transfer, they achieve sub-optimal performance in our zero-shot setting. Notably, ADA-GAD even obtains the best results on Amazon. For these methods, cross-domain performance heavily depends on the inherent inter-domain similarity between source and target graphs, and Amazon happens to be an ideal case. Nevertheless, they fail to generalize robustly across all unseen domains. Conversely, by learning a domain-invariant criterion of cross-relation consistency and node-neighborhood consistency, RAIL-GAD ensures highly robust and superior zero-shot detection capabilities across diverse unseen multiplex graphs.

\paragraph{Ablation Study.}
Table \ref{tab:ablation} details the ablation study of RAIL-GAD. The complete model consistently achieves the best performance, validating our overall design. Notably, removing either the Neighborhood Expert (w/o Neigh. Expert) or the Relation Expert (w/o Rel. Expert) causes a performance degradation, especially for the Neighborhood Expert. This indicates that both cross-relational and neighborhood contextual inconsistencies are critical signals for cross-domain anomaly detection. More specifically, omitting either fine-grained discrepancy vector ($\mathbf{d}^{\mathrm{pair}}$ or $\mathbf{d}^{\mathrm{loo}}$) has only a slight impact on performance, suggesting that either metric can effectively capture cross-relational inconsistencies and they mutually support each other. A similar trend is observed for $\mathbf{d}^{\mathrm{rc}}$ and $\mathbf{d}^{\mathrm{hc}}$. Furthermore, discarding the score fusion module (w/o $s^{\mathrm{or}}$)—which forces the model to treat anomaly signals from both experts equally—leads to significant degradation, proving the necessity of collaborative optimization.

\begin{table}[t]
\centering
\small
\begin{tabular}{lcc}
\toprule
\textbf{Ablation} & \textbf{Avg. AUROC} & \textbf{Avg. AUPRC} \\
\midrule
w/o $\mathbf{d}^{\mathrm{pair}}$ & 77.92 & 37.13 \\
w/o $\mathbf{d}^{\mathrm{loo}}$  & 77.83 & 37.44 \\
w/o Rel. Expert & 75.81 & 32.84 \\
\midrule
w/o $\mathbf{d}^{\mathrm{rc}}$   & 78.03 & 37.71 \\
w/o $\mathbf{d}^{\mathrm{hc}}$   & 77.96 & 37.27 \\
w/o Neigh. Expert & 68.82 & 22.09 \\
\midrule
w/o $s^{\mathrm{or}}$ & 76.05 & 32.86 \\
\midrule
\textbf{RAIL-GAD} & \textbf{78.92} & \textbf{37.99} \\
\bottomrule
\end{tabular}
\caption{Ablation Study.}
\label{tab:ablation}
\end{table}

\paragraph{Impact of Pre-training Graph Count.}
Table \ref{tab:training_graph_count} investigates the impact of the number of pre-training graphs on zero-shot performance. Generally, increasing the pre-training domains enhances model transferability, evidenced by the steady performance gains on Amazon, YelpChi, and IMDB, which is consistent with existing multi-domain pre-training studies~\cite{liang2026unified,liu2023towards,xia2022survey}. However, the performance improvements are slight, indicating that our model is highly robust to the quantity of pre-training domains. Notably, on Freebase, using only Amazon as a single source domain already achieves the best results. This demonstrates that our design of modeling relative discrepancies does not rely on a massive number of pre-training domains to ensure strong generalizability.

\begin{table}[t]
\centering
\small
\setlength{\tabcolsep}{2pt}
\begin{tabular}{clcc}
\toprule
\textbf{Target} & \textbf{Pre-training Graphs} & \textbf{AUROC} & \textbf{AUPRC} \\ 
\midrule
\multirow{3}{*}{\textbf{Amazon}}   
 & YelpChi                     & 80.04\std{0.97} & 27.67\std{1.48} \\
 & YelpChi, IMDB               & 83.98\std{0.08} & 30.63\std{0.43} \\
 & YelpChi, IMDB, Freebase     & 84.55\std{0.04} & 33.33\std{1.04} \\
\midrule
\multirow{3}{*}{\textbf{YelpChi}}  
 & Amazon                      & 74.38\std{0.02} & 29.93\std{0.01} \\
 & Amazon, IMDB                & 74.57\std{0.03} & 30.29\std{0.06} \\
 & Amazon, IMDB, Freebase      & 74.82\std{0.03} & 30.72\std{0.04} \\      
\midrule
\multirow{3}{*}{\textbf{IMDB}}     
 & Amazon                      & 73.93\std{0.00} & 39.12\std{0.00} \\
 & Amazon, YelpChi             & 74.02\std{0.00} & 39.49\std{0.01} \\
 & Amazon, YelpChi, Freebase   & 74.03\std{0.00} & 39.59\std{0.00} \\   
\midrule
\multirow{3}{*}{\textbf{Freebase}} 
 & Amazon                      & 82.70\std{0.02} & 51.12\std{0.31} \\
 & Amazon, YelpChi             & 82.25\std{0.02} & 48.45\std{0.14} \\
 & Amazon, YelpChi, IMDB      & 82.22\std{0.01} & 48.35\std{0.09} \\            
\bottomrule
\end{tabular}
\caption{Impact of Pre-training Graph Count.}
\label{tab:training_graph_count}
\end{table}

\paragraph{Case Study.}
Since anomalies in IMDB and Freebase are manually injected and traceable, we can examine whether the two experts specialize in different anomaly patterns. Each dataset contains 200 non-overlapping \emph{clique anomalies} and 200 \emph{feature anomalies}. To inject clique anomalies, nodes are randomly selected and connected pairwise under certain relations into fully connected cliques until 200 anomalous nodes are obtained. Consequently, these nodes exhibit abnormally dense interactions in some relations, thereby inducing cross-relation inconsistency. To inject feature anomalies, another 200 nodes are randomly selected, and their feature vectors are swapped with other nodes in graph. Since their neighborhood structures remain unchanged, the perturbed features become inconsistent with their local contexts, resulting in neighborhood contextual inconsistency.

\begin{figure}[t]
  \centering
  \includegraphics[width=\linewidth]{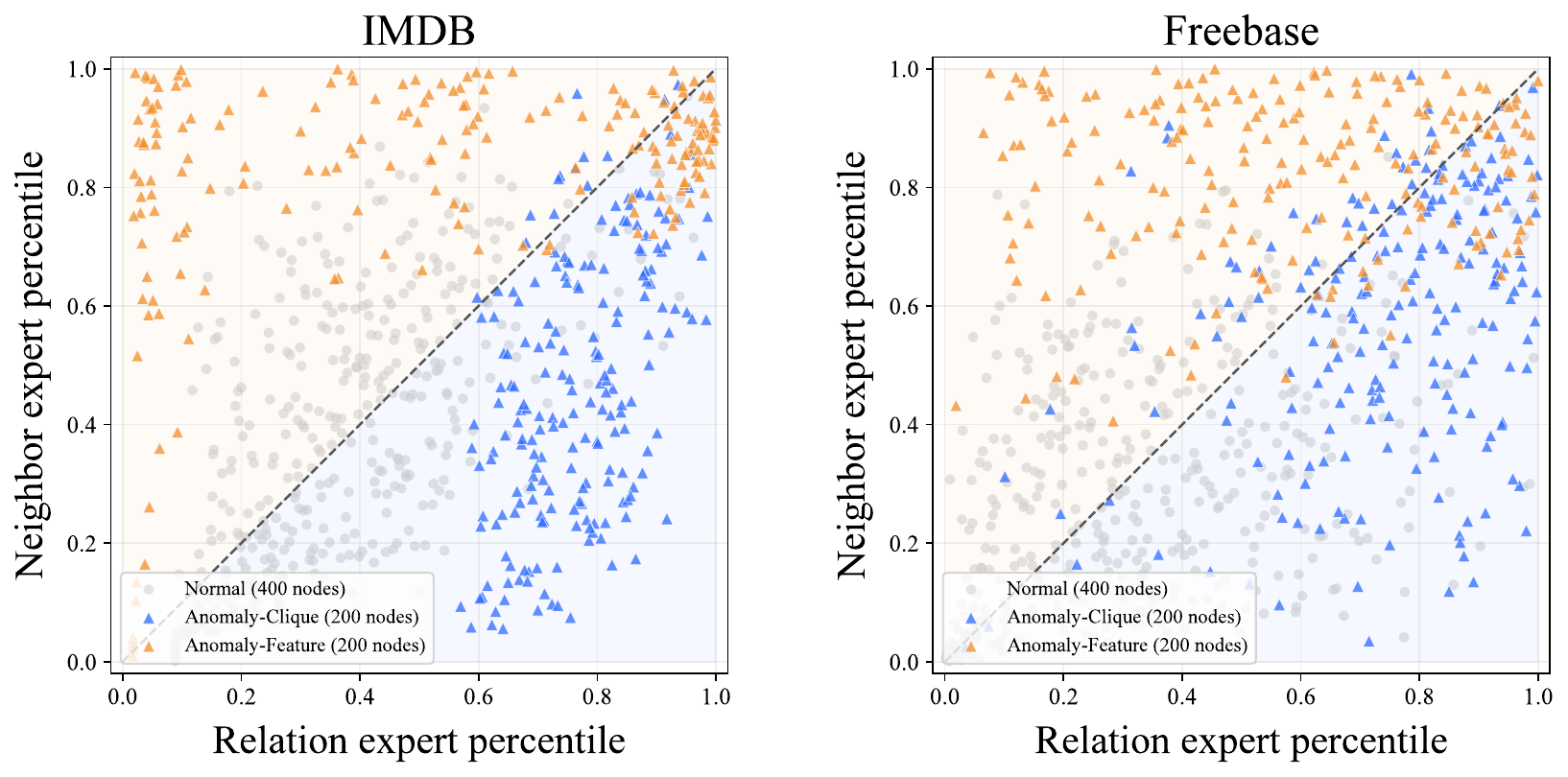}
  \caption{Visualization of anomaly scores from the two experts for normal and anomalous nodes.}
  \label{fig:case_study}
\end{figure}

Figure~\ref{fig:case_study} plots the percentile ranks of the scores produced by the two experts. 
As expected, feature anomalies are concentrated in the upper region and mostly above the diagonal, showing that they are more strongly identified by the neighborhood expert. In contrast, clique anomalies mainly lie in the right region and lie below the diagonal, showing that they are favored by the relation expert. Points in the upper-right region receive strong evidence from both experts, whereas normal nodes, as expected, are concentrated in the lower-left region. This consistent trend observed across IMDB and Freebase validates the complementary capabilities of the two experts.

\begin{figure}[t]
  \centering
  \includegraphics[width=\linewidth]{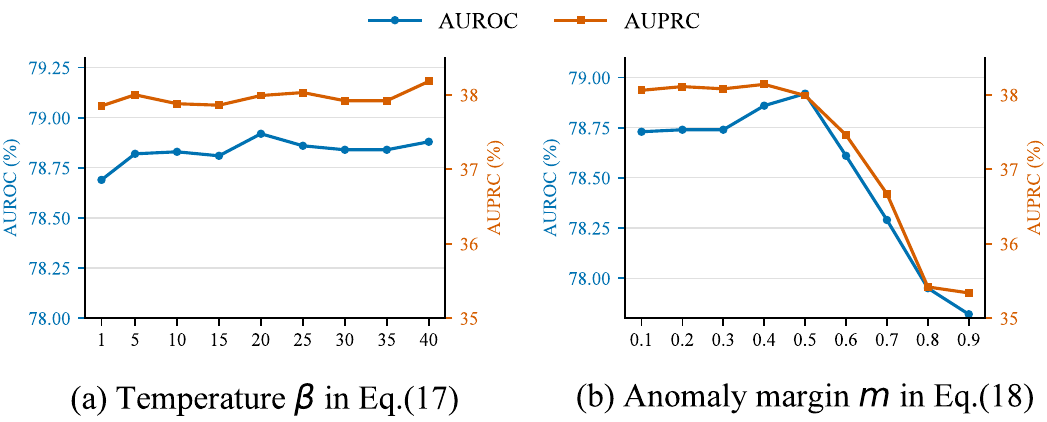}
  \caption{Analysis of temperature $\beta$ in log-sum-exp operation and anomaly margin $m$ in loss function.}
  \label{fig:hyperparameter}
\end{figure}

\paragraph{Hyperparameter Analysis.}
Figure~\ref{fig:hyperparameter} reports the sensitivity to the temperature hyperparameter $\beta$ in Eq.~\eqref{eq:log_sum_exp} and the anomaly margin $m$ in Eq.~\eqref{eq:loss}. RAIL-GAD remains stable for $m \in [0.1, 0.5]$, but larger margins progressively reduce the  performance. This degradation occurs because the normalized distance operator $\delta(\cdot, \cdot)$ paired with the RMS function inherently constrains the scores to a relatively small range. Thus, an excessively large margin imposes an unrealistic optimization objective, destabilizing model training. Conversely, the model is substantially less sensitive to $\beta$, showing a slight performance gain as $\beta$ increases.

\section{Conclusion}
In this paper, we investigate zero-shot node anomaly detection on multiplex graphs. To overcome the limitations of existing methods that either overlook crucial multi-relational semantics or lack cross-domain transferability, we propose RAIL-GAD, a novel framework that captures domain-invariant relative inconsistencies. This design enables multi-domain pre-training and effective zero-shot transfer. Specifically, our collaborative dual-expert mechanism, combining a Relation Expert and a Neighborhood Expert, fine-grainedly captures both intra- and cross-relation anomaly signals. Extensive experiments show that RAIL-GAD significantly outperforms state-of-the-art baselines in zero-shot scenarios. Further analysis confirms its strong generalizability and the effectiveness of the dual-expert design. Our work is the first attempt at cross-domain zero-shot node anomaly detection on multiplex graphs, and we hope it sparks further research on this topic.

\section*{Acknowledgments}
This work was supported by the National Natural Science Foundation of China (No. 62422210, No. 62672342) and the Emerging Frontiers Cultivation Program of Tianjin University Interdisciplinary Center.

\bibliography{aaai2027}

\end{document}